%% file: main.tex
\documentclass[10pt,twocolumn,letterpaper]{article}

\PassOptionsToPackage{table}{xcolor}
\usepackage{cvpr}

\input{preamble}

\definecolor{cvprblue}{rgb}{0.21,0.49,0.74}
\usepackage[pagebackref,breaklinks,colorlinks,allcolors=cvprblue]{hyperref}
\hypersetup{pdftitle={UA-WAM}}

\input{metadata}

\begin{document}

\maketitle

\input{content/main_body}

\clearpage
\input{content/llm_statement}

{\small
\bibliographystyle{ieeenat_fullname}
\bibliography{references}
}

\clearpage
\maketitlesupplementary
\appendix

\setcounter{table}{0}
\setcounter{figure}{0}
\setcounter{equation}{0}

\renewcommand{\thetable}{S\arabic{table}}
\renewcommand{\thefigure}{S\arabic{figure}}
\renewcommand{\theequation}{S\arabic{equation}}

\renewcommand{\theHtable}{supp.\arabic{table}}
\renewcommand{\theHfigure}{supp.\arabic{figure}}
\renewcommand{\theHequation}{supp.\arabic{equation}}

\input{content/supplementary_body}

\end{document}

%% file: preamble.tex
\usepackage[utf8]{inputenc}
\usepackage[T1]{fontenc}
\usepackage{multirow}
\usepackage{tabularx}
\usepackage{newunicodechar}
\usepackage{placeins}
\usepackage[percent]{overpic}
\usepackage{microtype}
\input{math_commands}

\definecolor{meanblue}{RGB}{235,247,239}

\newunicodechar{（}{(}
\newunicodechar{）}{)}
\newunicodechar{°}{\ensuremath{^{\circ}}}

%% file: math_commands.tex
\usepackage{amsmath,amsfonts,bm}

\def\eqref#1{equation~\ref{#1}}

\def\1{\bm{1}}

\DeclareMathAlphabet{\mathsfit}{\encodingdefault}{\sfdefault}{m}{sl}
\SetMathAlphabet{\mathsfit}{bold}{\encodingdefault}{\sfdefault}{bx}{n}



%% file: metadata.tex
\def\confName{CVPR}
\def\confYear{2027}
\title{UA-WAM: Unified Action Representation For World Action Model}
\iftoggle{cvprfinal}{\input{authors}}{\author{Anonymous authors}}

%% file: authors.tex
\author{
Dong Fang$^{1}$ \quad Youjun Wu$^{2}$ \quad Feixuan Huang$^{3}$ \quad Yuxiang Gao$^{3}$ \\
Rui Zhang$^{4}$ \quad Yunlong Wang$^{5}$ \quad Yuanxin Zhong$^{5}$ \\
$^{1}$Fudan University \quad $^{2}$Hefei University of Technology \\
$^{3}$Southeast University \\
$^{4}$Beijing University of Posts and Telecommunications \quad $^{5}$Rimbot Inc.
}

%% file: content/main_body.tex
\begin{abstract}Learning dexterous manipulation with world action models (WAMs) is limited by the scarcity of dexterous-hand data and their fragmentation across hardware designs, which hinder joint training across embodiments. We present UA-WAM, a WAM framework with an explicit, unified action representation for heterogeneous dexterous hands. This representation accommodates diverse robotic hands, even human-hand data in a shared space, enabling cross-embodiment training. Compared with a recent state-of-the-art cross-embodiment method, UA-WAM reduces mean per-joint angular error (MPJAE) from 15.63° to 0.16° and mean per-joint position error (MPJPE) from 18.51 mm to 0.18 mm, corresponding to reductions of 98.98\% and 99.03\%, respectively. Further experiments show that incorporating data from other embodiments improves reconstruction accuracy for a target embodiment. The proposed representation also generalizes to previously unseen dexterous hands, objects and background. Real-robot manipulation experiments demonstrate that UA-WAM consistently outperforms baseline WAMs and related cross-hand-embodiment methods. These results demonstrate the potential of unified action representations for training embodied foundation models on heterogeneous hand data.
\end{abstract}

\begin{figure*}[t]
    \centering
    \includegraphics[width=\textwidth]{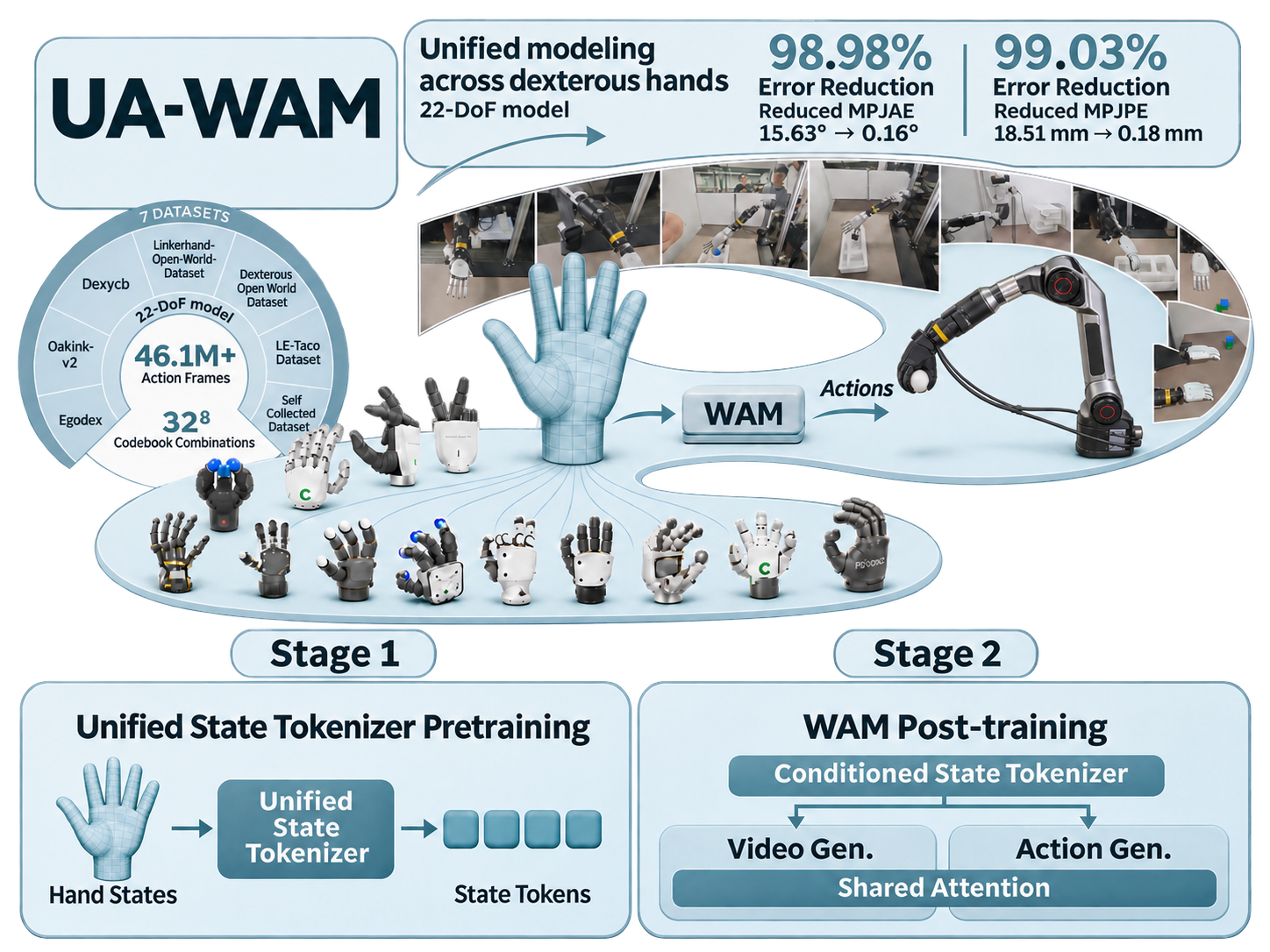}
    \caption{Overview. UA-WAM is a WAM framework that enables cross-embodiment learning through a unified explicit representation of action states.}
    \label{fig:overview}
\end{figure*}

\section{Introduction}

Embodied intelligence~\citep{long2025embodied,gupta2021embodied} has recently attracted increasing attention, yet current vision-language-action models~\citep{brohan2023rt2,kim2024openvla,grover2025genvla,xlvla2026,wen2025grdextertechnicalreport} and world-action models~\citep{cen2025worldvla,ye2026gigaworld,kim2025dwm,kim2026cosmospolicy,goswami2026dexwm} still struggle with tasks that require fine-grained manipulation. While recent work has explored efficient action tokenization for VLA models~\citep{pertsch2025fast}, these approaches focus on action sequences rather than robot state representations. To meet the growing demand for human-like dexterous manipulation, the community is increasingly moving from parallel grippers toward dexterous hands~\citep{billard2019dexterous,shaw2023leaphand,huang2025humanlike}. However, progress in dexterous-hand learning is hindered by the large variation in hardware configurations, joint definitions, control conventions, and degrees of freedom across different hand embodiments. These inconsistencies make it difficult to share data, train models jointly, or build scalable dexterous manipulation systems.

Motivated by the observation that modern dexterous-hand designs are increasingly converging toward human-hand-like kinematic structures, we propose a Unified Dexterous Hand Model (UDHM, Figure~\ref{fig:overview}), a standardized hand representation that covers a broad range of dexterous-hand embodiments, including the human hand. UDHM treats the human hand as an additional dexterous embodiment and maps both human and robot-hand states into a shared active-joint interface. This enables heterogeneous dexterous-hand datasets to be used jointly while preserving embodiment-specific kinematic information. Our experiments further show that incorporating human-hand data~\citep{yang2022oakink,hoque2026egodex,chao2021dexycb} significantly improves model performance.

\begin{figure*}[t]
    \centering
    \includegraphics[width=1.0\linewidth]{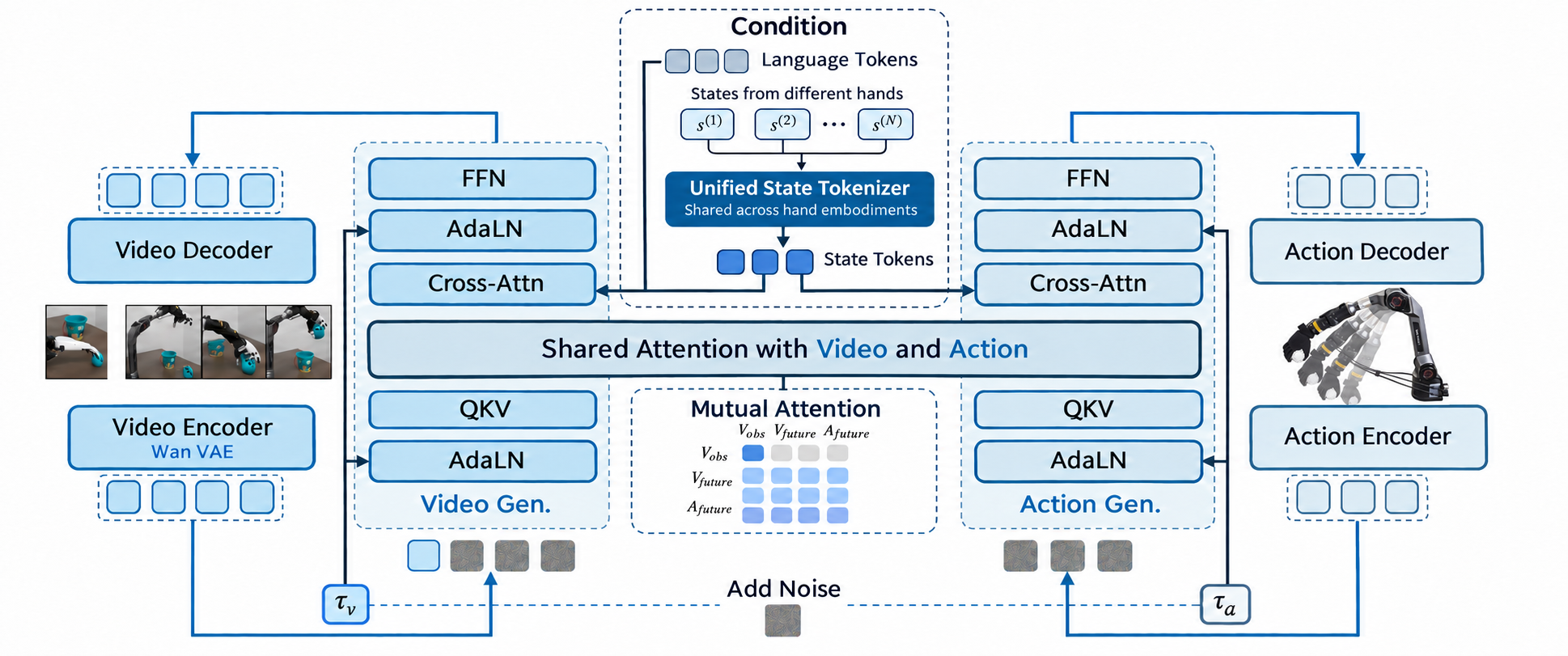}
    \caption{Pipeline. UA-WAM builds on OpenWAM-$\alpha$, pairing a vision and action generator with a unified state encoder for cross-embodiment learning.}
    \label{fig:architecture}
\end{figure*}

Building on UDHM, we introduce UniDexTok, a unified tokenizer for dexterous-hand states across
different hand morphologies. Unlike UniHM~\citep{zhang2026unihm}, which train separate hand-specific encoder for each robot hand, UA-WAM shares UniDexTok, a single unified tokenizer across all embodiments, as shown in Figure~\ref{fig:architecture}. UniDexTok shares not only the encoder and decoder but also the codebook across embodiments. The shared encoder maps heterogeneous hand states into a common latent coordinate system before quantization, and the shared decoder gives discrete tokens a consistent cross-hand interpretation. This design encourages transferable structure across different hand morphologies and avoids learning isolated hand-specific latent spaces. As a result, an unseen hand can be projected into the existing token space without training a new tokenizer from scratch, enabling zero-shot transfer~\citep{zha2026lap} and efficient few-shot adaptation~\citep{li2025controlvla} with limited target-domain data. Reconstruction experiments show that this unified tokenizer substantially outperforms UniHM, reducing both joint-angle and Cartesian reconstruction errors across multiple dexterous hands.

Building on UniDexTok, we introduce a unified dexterous-hand state learning pipeline that trains on real robot-hand data from multiple dexterous-hand datasets~\citep{hoque2026egodex,let2026,yang2022oakink,dexora2026,linkerhand2026,chao2021dexycb}. The pipeline first standardizes heterogeneous human and robot hand states with UDHM, and then learns shared discrete state tokens with UniDexTok. This standardization step is essential because the main bottleneck of real dexterous-hand data is not only data quantity, but also data usability: existing datasets differ in joint order, control order, dimensionality, and units, including radians, degrees, and discretized bins. We unify these heterogeneous datasets under a common standard and learn directly from standardized real hand states, rather than obtaining robot-hand data by retargeting~\citep{maniptrans2025,xin2025retargeting} MANO~\citep{romero2017mano} trajectories, which can introduce geometric mismatch, or by relying on simulation~\citep{wang2023dexgraspnet}, which suffers from the sim-to-real gap~\citep{pan2026beyond,zeng2026dexsim2real,hsieh2025dexscrew}. To our knowledge, this is the first robot state tokenizer trained on real cross-embodiment dexterous-hand data.

Building on UDHM and UniDexTok, we further introduce UA-WAM, a unified world action model for cross-embodiment dexterous manipulation. UA-WAM is built upon OpenWAM-$\alpha$, retaining its pretrained video-generation backbone and flow-matching action expert. Canonicalized hand states are encoded by the pretrained UniDexTok into a compact sequence of discrete codes. The corresponding code embeddings are mapped through a projection into the model's conditioning context space and concatenated with language embeddings, providing state conditioning to both the video-generation and action-generation branches through cross-attention. This design enables action generation to condition on structured inter-joint relationships and shared state semantics across heterogeneous hand embodiments, without requiring hand-specific state encoders.

Our main contributions are as follows:
\begin{itemize}
    \item We propose UDHM, a unified hand model that aligns human and robot-hand states through a shared active-joint interface while preserving embodiment-specific kinematics, enabling joint learning from heterogeneous real-world hand data.

    \item We introduce UniDexTok, a cross-embodiment state tokenizer with a shared encoder, codebook, and decoder, supporting state encoding and few-shot adaptation for unseen hands.

    \item We develop UA-WAM by integrating UDHM and UniDexTok into state conditioning for cross-embodiment dexterous manipulation, without requiring hand-specific state encoders.
\end{itemize}
\section{Related work}
\paragraph{Proprioceptive state representation.}
VLA and WAM policies incorporate proprioception through continuous projections or discrete token representations. $\pi_{0.5}$ normalizes each state dimension, discretizes it independently into scalar bins, and serializes the resulting indices as part of the language prompt~\citep{intelligence2025pi05}. This design reuses the pretrained language-token interface, but the tokenizer itself does not capture correlations among joints or provide a shared state vocabulary across embodiments. WAMs also incorporate proprioception as a conditioning signal. For example, OpenWAM-$\alpha$ linearly projects continuous proprioceptive states into conditioning tokens and appends them to the language context to condition both video and action generation~\cite{wang2026openwam}. ThinkProprio similarly maps discretized proprioceptive values to tokens in the VLM vocabulary and uses them to guide state-aware visual reasoning, showing the benefit of introducing robot state before multimodal feature fusion~\citep{wang2026thinkproprio}. These approaches incorporate robot state through scalar discretization or continuous projection, without explicitly learning a discrete vocabulary of joint configurations shared across dexterous-hand embodiments. UA-WAM instead uses UniDexTok to encode standardized hand states into a shared discrete representation for proprioceptive conditioning.
\paragraph{Cross-embodiment state representation.}
 UniHM introduces a shared codebook for heterogeneous dexterous hands, while retaining hand-specific encoders and decoders to map each embodiment into and out of the common token space~\citep{zhang2026unihm}. Its robot-hand sequences are obtained by retargeting human-hand trajectories, which couples token learning with the accuracy of the retargeting procedure. In contrast, UniDexTok uses UDHM to standardize native human- and robot-hand joint states before tokenization, allowing unified encoder, codebook, and decoder to be trained directly on real cross-embodiment data.
\paragraph{Retargeting-based dexterous data generation.}
Many recent methods address the scarcity of dexterous-hand data by converting human demonstrations into robot-hand trajectories.
UniHM uses MANO hand data as the source and retargets the same human motion to several robot hands, such as Shadow, Allegro, and LEAP~\citep{shaw2023leaphand}, so that different hands receive approximately paired action sequences~\citep{zhang2026unihm}.
UniDex builds a robot-centric corpus from egocentric RGB-D hand-object interaction datasets such as H2O, HOI4D, HOT3D, and TACO by retargeting human motions into executable dexterous-hand trajectories~\citep{zhang2026unidex}.
Its pipeline aligns fingertips through inverse kinematics, introduces a 6-DoF dummy base offset for palm adjustment, and handles mimic-joint constraints for hands such as Inspire and Oymotion.
Latent Action Diffusion learns paired actions across different end effectors through retargeted human poses~\citep{bauer2026latent}.
CrossDex uses MANO eigengrasps as a unified action space and retargets the resulting hand pose into the joint positions of each robot hand~\citep{yuan2024crossdex}.
These approaches are effective for producing executable demonstrations, but the retargeting step necessarily changes the native state and can introduce geometric mismatch.

\section{Method}
\label{sec:method}

\begin{figure}[t]
    \centering
    \includegraphics[width=\linewidth]{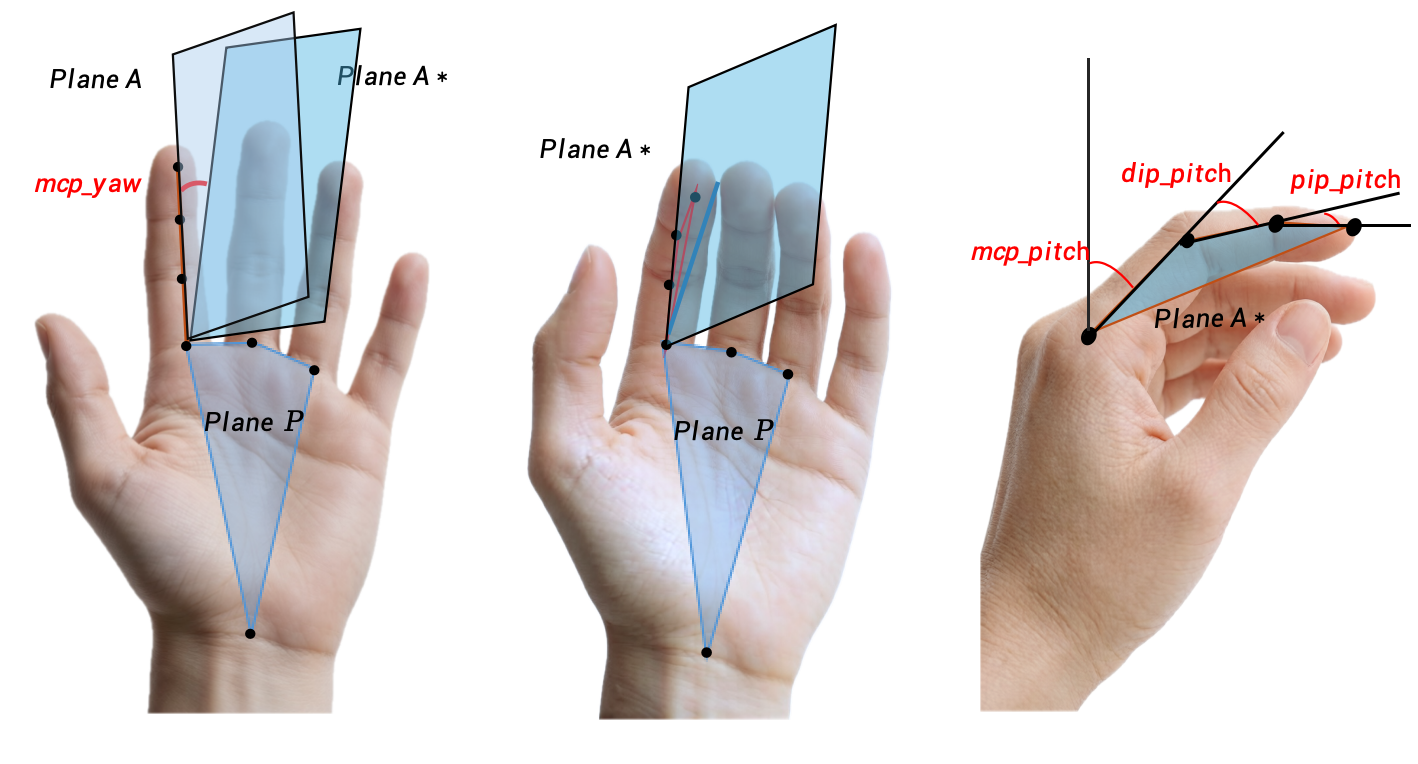}
    \caption{UDHM kinematic parameterization. The model fits a palm plane, defines local motion axes, and reconstructs each finger chain with analytically defined forward kinematics.}
    \label{fig:UDHM_fk}
\end{figure}

\subsection{Problem formulation and framework overview}

We consider a cross-embodiment dexterous manipulation policy operating on a set of robotic and human-like hand embodiments $\mathcal{H}$. For an embodiment $h\in\mathcal{H}$, the policy receives multi-view visual observations $\mathcal{I}_t^{(h)}$, a language instruction $\ell$, the arm state $q_{t}^{\mathrm{arm}}$, and the native dexterous-hand state $q_{t}^{(h)}$. It predicts an action chunk
\begin{equation}
    A_{t:t+H-1}^{(h)}
    =
    \left[
    a_t^{(h)},\ldots,a_{t+H-1}^{(h)}
    \right],
\end{equation}
where $H$ denotes the action horizon. Direct joint training is difficult because $q_t^{(h)}$ and $a_t^{(h)}$ vary in dimensionality, joint ordering, units, and kinematic semantics across hand embodiments.

\subsection{Unified Dexterous Hand Model}

UDHM defines a canonical 22-DoF semantic interface following the kinematic organization of a human-like dexterous hand. Each canonical coordinate is assigned a fixed physical meaning, such as thumb opposition, metacarpophalangeal abduction, or interphalangeal flexion. 
For each embodiment $h$, we define a deterministic mapping
\begin{equation}
    x_t^{(h)}
    =
    \mathcal{M}_{h}\left(q_t^{(h)}\right),
    \qquad
    x_t^{(h)}\in\mathbb{R}^{22},
\end{equation}
where $\mathcal{M}_{h}$ reorders native joints, converts their units and signs, and inserts each available joint into the corresponding UDHM coordinate. Coordinates absent from embodiment $h$ are set to zero.

\subsection{UniDexTok state tokenizer}

UniDexTok learns a discrete representation of standardized hand states. Given the state ${x}_t^{(h)}$  and an embodiment label $h$, the encoder produces $N$ latent state features:
\begin{equation}
    Z_e
    =
    E_{\phi}
    \left(
    {x}_t^{(h)},e_h
    \right),
    \qquad
    Z_e\in\mathbb{R}^{N\times d_s},
\end{equation}
where $e_h$ is a learned embodiment embedding. The embedding allows a shared encoder to account for embodiment-specific constraints while keeping all hand states in the same latent coordinate system.

To increase the capacity of the discrete representation without introducing a prohibitively large codebook, UniDexTok factorizes each latent feature into $G$ channel groups. For latent position $n$ and group $g$, quantization selects the nearest entry from the group-specific codebook $\mathcal{C}_g$:
\begin{equation}
    c_{n,g}
    =
    \arg\min_{k\in\{1,\ldots,K\}}
    \left\|
    z_{e,n,g}-e_{g,k}
    \right\|_2^2,
\end{equation}
where $e_{g,k}$ denotes the $k$-th embedding in codebook group $g$. The quantized representation at position $n$ is obtained by concatenating the selected group embeddings:
\begin{equation}
    z_{q,n}
    =
    \operatorname{Concat}
    \left(
    e_{1,c_{n,1}},
    \ldots,
    e_{G,c_{n,G}}
    \right).
\end{equation}
The resulting sequence $Z_q=[z_{q,1},\ldots,z_{q,N}]$ preserves the discrete codebook structure while retaining sufficient capacity to represent coordinated multi-joint configurations.

The shared decoder reconstructs the canonical hand state:
\begin{equation}
    \widehat{{x}}_t^{(h)}
    =
    D_{\psi}\left(Z_q,e_h\right).
\end{equation}
UniDexTok is trained using a reconstruction objective and a vector-quantization objective:
\begin{align}
    \mathcal{L}_{\mathrm{rec}}
    &=
    \left\|
    {x}_t^{(h)}
    -
    \widehat{{x}}_t^{(h)}
    \right\|_2^2,\\
    \mathcal{L}_{\mathrm{vq}}
    &=
    \left\|
    \operatorname{sg}[Z_e]-Z_q
    \right\|_2^2
    +
    \beta
    \left\|
    Z_e-\operatorname{sg}[Z_q]
    \right\|_2^2,
\end{align}
where $\operatorname{sg}[\cdot]$ denotes the stop-gradient operator and $\beta$ controls the commitment loss. The tokenizer objective is
\begin{equation}
    \mathcal{L}_{\mathrm{tok}}
    =
    \mathcal{L}_{\mathrm{rec}}
    +
    \lambda_{\mathrm{vq}}
    \mathcal{L}_{\mathrm{vq}}.
\end{equation}

Unlike scalar-wise discretization, UniDexTok quantizes jointly encoded hand states. Its discrete codes therefore describe coordinated hand configurations rather than independent values of individual joints.

\subsection{Policy training}

UA-WAM is trained in two stages. UniDexTok is first pretrained on standardized real hand states collected from human and robotic embodiments. In the second stage, we initialize the UA-WAM policy from the pretrained OpenWAM-$\alpha$ checkpoint and replace its scalar-wise proprioceptive encoding with a dedicated hand-state token pathway. A lightweight state adapter maps UniDexTok codes into the backbone embedding space, where they are fused with visual and language tokens to condition action generation. During policy training, we optimize the state adapter and policy parameters while keeping the UniDexTok encoder and codebook frozen, preserving the shared cross-embodiment state vocabulary.

Let $V$ denote the ground-truth future video latents and $A$ the
ground-truth action chunk. We independently sample Gaussian noise
$\epsilon_v \sim \mathcal{N}(0,I)$ and
$\epsilon_a \sim \mathcal{N}(0,I)$, together with noise levels
$\tau_v,\tau_a \in [0,1]$ from the corresponding training schedules.
The noisy video latents and actions are constructed as
\begin{equation}
    \begin{aligned}
    V_{\tau_v} &= (1-\tau_v)V + \tau_v\epsilon_v,\\
    A_{\tau_a} &= (1-\tau_a)A + \tau_a\epsilon_a.
    \end{aligned}
    \label{eq:joint_noising}
\end{equation}

The clean observation latents $V_{\mathrm{obs}}$ remain uncorrupted.
Conditioned on $V_{\mathrm{obs}}$ and the language--state context $C_t$,
the coupled video and action branches predict their respective
velocity fields:
\begin{equation}
    \left(v_\theta^{v},v_\theta^{a}\right)
    =
    F_\theta\!\left(
        V_{\tau_v}, A_{\tau_a}, \tau_v, \tau_a;
        V_{\mathrm{obs}}, C_t
    \right).
    \label{eq:joint_velocity}
\end{equation}
Here, $C_t$ includes the language embeddings and the state-conditioning
tokens derived from UniDexTok.

Under these linear interpolation paths, the target velocities are
$\epsilon_v-V$ and $\epsilon_a-A$. Following the OpenWAM training
recipe, we apply timestep-dependent loss weights to the video and
action objectives:
\begin{align}
    \mathcal{L}_{\mathrm{video}}
    &=
    \mathbb{E}\!\left[
        w_v(\tau_v)
        \left\|
            v_\theta^{v} - (\epsilon_v-V)
        \right\|_{M_v}^{2}
    \right],
    \label{eq:video_flow_loss}
    \\
    \mathcal{L}_{\mathrm{action}}
    &=
    \mathbb{E}\!\left[
        w_a(\tau_a)
        \left\|
            v_\theta^{a} - (\epsilon_a-A)
        \right\|_{M_a}^{2}
    \right],
    \label{eq:action_flow_loss}
\end{align}
where $w_v(\tau_v)$ and $w_a(\tau_a)$ are the timestep-dependent
weights provided by the corresponding flow-matching schedulers.
The notation $\|\cdot\|_{M}^{2}$ denotes the squared error averaged
over valid entries selected by the binary mask $M$.
The video objective excludes clean observation frames and padded
video entries, while the action mask excludes invalid or padded
timesteps and action dimensions.
The expectations are taken over training samples, Gaussian noise,
and noise levels.

The overall policy objective is
\begin{equation}
    \mathcal{L}_{\mathrm{policy}}
    =
    \lambda_{\mathrm{video}}\mathcal{L}_{\mathrm{video}}
    +
    \lambda_{\mathrm{action}}\mathcal{L}_{\mathrm{action}},
    \label{eq:policy_objective}
\end{equation}
where $\lambda_{\mathrm{video}}$ and $\lambda_{\mathrm{action}}$
balance the video and action objectives, respectively.
These modality-level coefficients are distinct from the
timestep-dependent weights $w_v$ and $w_a$.

\section{Experiments}
\label{sec:experiments}
We evaluate our method at two levels: state representation and
downstream real-robot manipulation. We first convert publicly available
and self-collected data into the UDHM representation to independently
pretrain UniDexTok, and compare its cross-embodiment state reconstruction
accuracy with UniHM under consistent data splits and evaluation
protocols. We then integrate the pretrained UniDexTok into
OpenWAM-$\alpha$ to construct UA-WAM, and compare its real-robot task
success rates against the original OpenWAM-$\alpha$ and
OpenWAM-$\alpha$+UniHM, with particular emphasis on zero-shot
generalization to unseen objects and scenes without additional
fine-tuning. We further conduct ablation studies to assess the
contributions of the shared tokenization design and human-hand
pretraining data.

\subsection{Experimental setup}
\paragraph{Hardware.}
Our real-world experiments use a 6-DoF AgileX robotic arm interchangeably equipped with 3 dexterous end-effectors: a first-generation Wuji Hand, Linker Hand L6, Linker Hand O6 . An Intel RealSense D435 provides top-view RGB-D observations, while a wrist-mounted Intel RealSense D405 provides wrist-view RGB-D observations. The complete experimental platform is shown in Fig. 6.

\begin{figure*}[t]
    \centering
    \includegraphics[width=\textwidth]{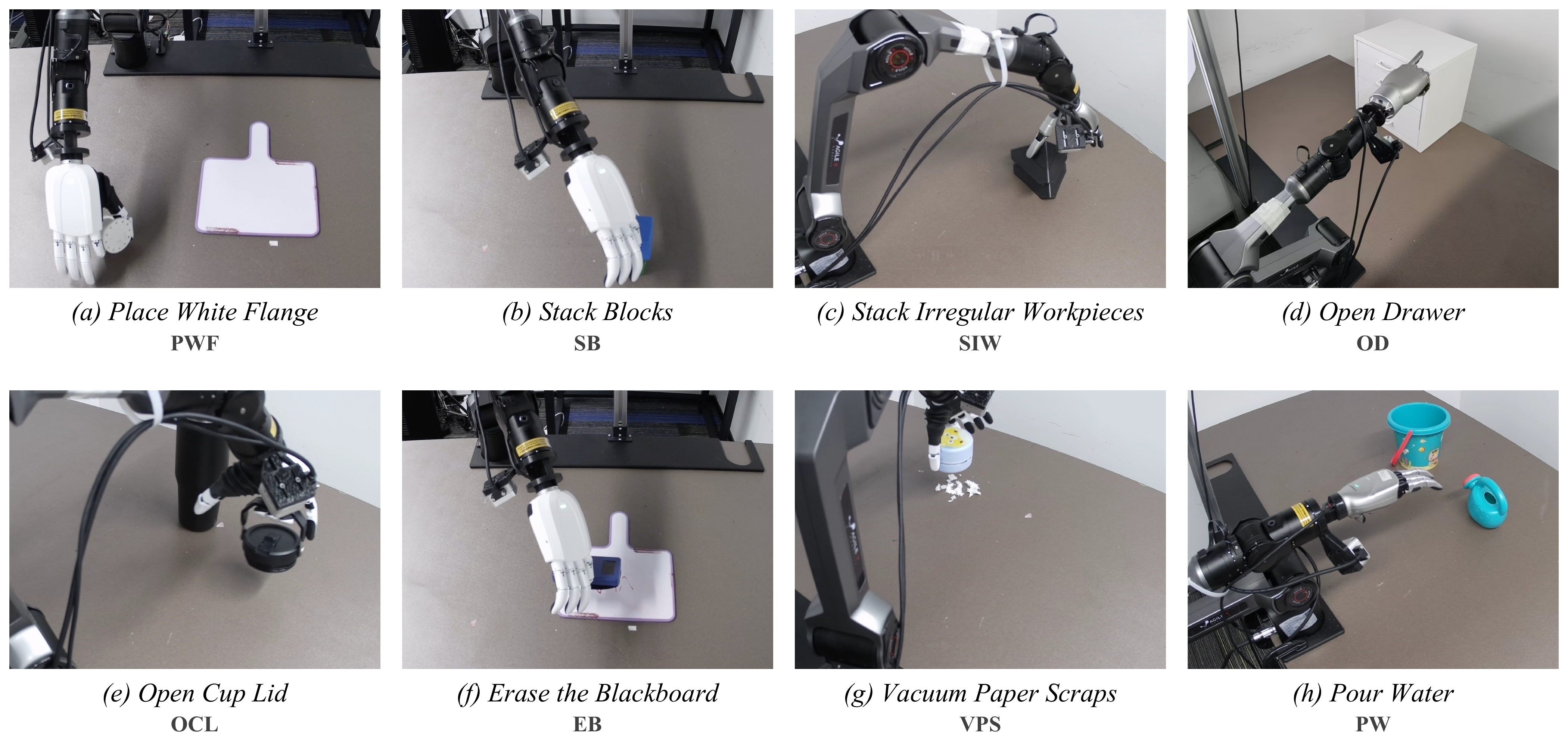}
    \caption{Real-world robotic manipulation tasks.}
    \label{fig:real_world_tasks}
\end{figure*}
\paragraph{Tasks and dataset.}
We design eight manipulation tasks covering pick-and-place, stacking of regular and irregular objects, container opening, tool use, and liquid manipulation to evaluate model performance across different manipulation types and dexterous-hand embodiments, as shown in figure~\ref{fig:real_world_tasks}. For each task, we collect 200 demonstrations with each of the three dexterous hands, yielding 4,800 demonstrations in total. Full task definitions are provided in the supplementary material.

\paragraph{Dataset.}
We pretrain UniDexTok using hand states from three complementary data sources. The first source contains human hand-object interaction datasets, including DexYCB~\citep{chao2021dexycb}, OakInk-v2~\citep{yang2022oakink}, and EgoDex~\citep{hoque2026egodex}, from which MANO poses or 21-joint keypoints are converted directly into the 22-dimensional UDHM representation without robot-specific retargeting. The second source comprises public real-world dexterous-hand datasets collected with LET~\citep{let2026}, Dexora~\citep{dexora2026}, and LinkerHand~\citep{linkerhand2026}. The third source consists of hand states extracted from our self-collected real-robot data. We divide each dataset into training and test sets using an 80\%/20\% split.

\paragraph{Metrics.}

We evaluate hand-state reconstruction quality in both joint-angle space and Cartesian space. Mean Per-Joint Angle Error (MPJAE) measures the average absolute difference between reconstructed and ground-truth joint angles. Mean Per-Joint Position Error (MPJPE) measures the average Euclidean distance between reconstructed and ground-truth joint positions. We also report fingertip position error, denoted as FK error. For downstream manipulation tasks, we evaluate policy performance using Success Rate (SR), defined as the percentage of evaluation trials that satisfy the predefined task-specific success criteria.

\subsection{Main results}
\paragraph{State reconstruction performance.}
We compare UniDexTok with UniHM, a closely related cross-hand
tokenizer baseline. For the UniHM baseline, we adapt the
retargeting-based data construction procedure described in its
paper~\cite{zhang2026unihm}. Specifically, we retarget human-hand
states from DexYCB to multiple dexterous hands, including
LinkerHand L6, LinkerHand L10, LinkerHand L20, and Robotera XHand1,
to obtain robot-hand training data. Following the UniHM setting,
we train a separate encoder and decoder for each hand embodiment.

We adopt two evaluation protocols to assess reconstruction
performance on both retargeted and real-world states. The first
evaluates UniHM and UniDexTok on the same DexYCB-derived retargeted
test states. The second evaluates both methods on the held-out
20\% split of the real-world datasets. These protocols examine
the benefits of learning a shared semantic representation directly
from real hand states, alongside its performance on retargeted data.

\begin{table*}[t]
\caption{Reconstruction comparison on various hands on both our datasets (no retargeting) and the retargeted DexYCB dataset.}
\label{tab:combined_results}
\centering
\small
\resizebox{\textwidth}{!}{
\begin{tabular}{lcccccccc}
\toprule
& \multicolumn{4}{c}{(a) on our datasets} & \multicolumn{4}{c}{(b) on the retargeted DexYCB dataset} \\[2pt]
& \multicolumn{2}{c}{MPJAE (deg) $\downarrow$} & \multicolumn{2}{c} {MPJPE (mm) $\downarrow$} & \multicolumn{2}{c}{MPJAE (deg) $\downarrow$} & \multicolumn{2}{c}{MPJPE (mm) $\downarrow$} \\
\cmidrule(lr){2-3}\cmidrule(lr){4-5}\cmidrule(lr){6-7}\cmidrule(lr){8-9}
\textbf{Hand} & UniHM & Ours & UniHM & Ours & UniHM & Ours & UniHM & Ours \\
\midrule
LinkerHand L6 & 16.81 & 0.15 & 13.79 & 0.15 & {\color[HTML]{333333} 1.22} & 0.42 & 1.13 & 1.09 \\
LinkerHand L10 & 17.95 & 0.15 & 12.69 & 0.13 & 5.80 & 3.05 & 4.72 & 4.86 \\
LinkerHand L20 & 16.92 & 1.08 & 14.40 & 0.91 & 9.25 & 7.04 & 6.75 & 6.58 \\
Robotera XHand1 & 15.10 & 0.15 & 20.31 & 0.18 & 1.34 & 0.79 & 1.47 & 1.35 \\
\midrule
Overall & 15.63 & 0.16 & 18.51 & 0.18 & 4.40 & 2.83 & 3.52 & 3.47 \\
\bottomrule
\end{tabular}
}
\end{table*}

Table~\ref{tab:combined_results} reports the core reconstruction comparison under the two evaluation protocols. On our datasets, UniDexTok reduces the average MPJAE from 15.63 degrees to 0.16 degrees and reduces the average MPJPE from 18.51 mm to 0.18 mm.  The improvement is consistent across LinkerHand L6, LinkerHand L10, LinkerHand L20, and Robotera XHand1, which suggests that UniDexTok does not only fit one specific hand type. On the retargeted DexYCB dataset, UniDexTok also obtains lower average MPJAE than UniHM, although the MPJPE gap is smaller. This result is reasonable because this protocol is closer to the retargeted data distribution used by UniHM. 

This result supports the central hypothesis of the paper: for state representation learning, preserving real hand states in a shared semantic space is more accurate than first retargeting those states into another embodiment.

\paragraph{Real-world experiments.}

\definecolor{meanblue}{RGB}{235,247,239}

\begin{table*}[t]
\centering
\caption{Real-world experiments success rates (\%) comparison across different hand embodiments.}
\label{tab:real_performance}

\renewcommand{\arraystretch}{1.15}
\setlength{\tabcolsep}{7pt}

\resizebox{\textwidth}{!}{%
\begin{tabular}{ll*{9}{c}}
\toprule
\textbf{Method}
& \textbf{Hand}
& \textbf{PWF}
& \textbf{SB}
& \textbf{SIW}
& \textbf{OD}
& \textbf{OCL}
& \textbf{EB}
& \textbf{VPS}
& \textbf{PW}
& \textbf{Mean} \\
\midrule

\multirow{3}{*}{OpenWAM-$\alpha$}
& Wuji
& 0.6 & 0.7 & 0.3 & 0.9 & 0.8 & 0.3 & 0.4 & 0.7 & 0.59 \\

& Linkerhand L6
& 0.5 & 0.6 & 0.1 & 0.8 & 0.7 & 0.2 & 0.1 & 0.6 & 0.45 \\

& Linkerhand O6
& 0.6 & 0.6 & 0.2 & \textbf{1.0} & \textbf{0.9}
& 0.2 & 0.2 & \textbf{0.8} & 0.56 \\

\rowcolor{meanblue}
& \textbf{Mean}
& 0.57 & 0.63 & 0.20 & 0.90 & 0.80 & 0.23 & 0.23 & 0.70 & 0.53 \\

\midrule

\multirow{3}{*}{OpenWAM-$\alpha$ + UniHM}
& Wuji
& 0.4 & 0.5 & 0.1 & 0.7 & 0.4 & 0.2 & 0.3 & 0.6 & 0.40 \\

& Linkerhand L6
& 0.3 & 0.3 & 0.0 & 0.6 & 0.2 & 0.1 & 0.1 & 0.3 & 0.24 \\

& Linkerhand O6
& 0.3 & 0.4 & 0.1 & 0.7 & 0.4 & 0.1 & 0.2 & 0.4 & 0.33 \\

\rowcolor{meanblue}
& \textbf{Mean}
& 0.33 & 0.40 & 0.07 & 0.67 & 0.33 & 0.13 & 0.20 & 0.43 & 0.32 \\

\midrule

\multirow{3}{*}{UA-WAM}
& Wuji
& \textbf{0.8} & \textbf{0.9} & \textbf{0.4}
& \textbf{1.0} & \textbf{0.9} & \textbf{0.5}
& 0.5 & 0.7 & \textbf{0.71} \\

& Linkerhand L6
& 0.6 & 0.6 & 0.2 & 0.8 & 0.7 & 0.2 & 0.3 & 0.6 & 0.50 \\

& Linkerhand O6
& 0.7 & 0.8 & 0.2 & \textbf{1.0} & \textbf{0.9}
& 0.3 & \textbf{0.6} & 0.5 & 0.63 \\

\rowcolor{meanblue}
& \textbf{Mean}
& 0.70 & 0.77 & 0.27 & 0.93 & 0.83 & 0.33 & 0.47 & 0.60 & 0.61 \\

\bottomrule
\end{tabular}%
}
\end{table*}

Table~\ref{tab:real_performance} presents a
comparison of the methods across three dexterous hands and
eight tasks. The evaluated embodiments are the Wuji Hand,
LinkerHand L6, and LinkerHand O6. We consider two baselines:
the original OpenWAM-$\alpha$ with its original proprioceptive
state encoding, and OpenWAM-$\alpha$+UniHM, which uses the same
backbone and training recipe while incorporating UniHM as the
hand-state tokenizer.

UA-WAM achieves an overall success rate of 61.25\% ,
compared with 53.33\% for OpenWAM-$\alpha$ and
32.08\% for OpenWAM-$\alpha$+UniHM, corresponding to
absolute improvements of 7.92 and 29.17 percentage points,
respectively. At the embodiment level, success rates increase
from 58.75\% to 71.25\% for the Wuji Hand, from 45.00\% to
50.00\% for LinkerHand L6, and from 56.25\% to 62.50\% for
LinkerHand O6, relative to OpenWAM-$\alpha$. The corresponding
gains are 12.50, 5.00, and 6.25 percentage points, indicating
higher average success rates across all three embodiments.
All aggregate rates and performance differences are computed
from the unrounded task-level values.

The OpenWAM-$\alpha$+UniHM baseline evaluates UniHM as a
hand-state representation within the WAM policy, rather than
reproducing the complete UniHM manipulation pipeline.
The original UniHM framework combines token-based trajectory
generation with physics-guided dynamic refinement, which
optimizes generated joint trajectories to improve physical
feasibility and temporal consistency~\cite{zhang2026unihm}.Therefore, the performance reported by UniHM reflects the combined pipeline, and the benefits of its refinement stage may not transfer to a representation-only integration. As shown in the table, when the action optimization stage in the original UniHM pipeline is omitted, OpenWAM-$\alpha$ + UniHM underperforms the OpenWAM-$\alpha$ baseline, indicating that incorporating UniHM leads to a performance degradation.

\subsection{Generalization}

\noindent\textbf{Generalization to Unseen Hand Embodiments.}
We further evaluate the generalization capability of UniDexTok to a new hand embodiment not seen during training. Using the Inspire RH56E2 hand, which features six active joints and a kinematic structure distinct from all hands in the training set, we evaluate both zero-shot transfer and few-shot fine-tuning. The unified encoder, trained on diverse multi-embodiment data, establishes a shared representation space that provides the foundation for zero-shot and few-shot generalization. For few-shot adaptation, we fine-tune UniDexTok on only 4,528 frames, corresponding to 6.2\% of the full Inspire dataset, for two epochs without any architectural modification.

\medskip
\noindent\textbf{Generalization to Unseen Objects and Scenes.}
\begin{table}[t]
\centering
\caption{Comparison of generalization performance (success rates \%) across different poses, objects, and backgrounds.}
\label{tab:generalization}
\small
\renewcommand{\arraystretch}{1.15}
\setlength{\tabcolsep}{2pt}
\definecolor{generalizationblue}{RGB}{230,242,255}

\begin{tabularx}{\columnwidth}{@{}Xcccc@{}}
\toprule
\textbf{Method}
& \textbf{Pose}
& \textbf{Object}
& \textbf{Background}
& \textbf{Mean} \\
\midrule

OpenWAM-$\alpha$
& 0.4 & 0.2 & 0.5 & 0.37 \\

OpenWAM-$\alpha$ + UniHM
& 0.2 & 0.1 & 0.3 & 0.20 \\

\rowcolor{generalizationblue}
UA-WAM
& \textbf{0.5}
& \textbf{0.4}
& \textbf{0.6}
& \textbf{0.50} \\

\bottomrule
\end{tabularx}
\end{table}
We evaluate zero-shot generalization under three types of variation:
object pose, object identity, and background. Pose variations change
the initial positions and orientations of the manipulation objects
while keeping object identities and task goals unchanged. Object
variations replace training objects with unseen instances that differ
in appearance, size, or geometry while retaining the functional
properties required for task completion. Background variations change
the visual scene, including tabletop appearance, lighting, and
surrounding distractors, while preserving the manipulation objects
and task goals.

As shown in Table~\ref{tab:generalization}, UA-WAM achieves success
rates of 50.00\%, 40.00\%, and 60.00\% under pose, object, and
background variations, respectively. These exceed OpenWAM-$\alpha$
by 10.00, 20.00, and 10.00 percentage points, and exceed
OpenWAM-$\alpha$+UniHM by 30.00 percentage points in each condition.
Averaged across the three conditions, UA-WAM achieves 50.00\%,
compared with 36.67\% for OpenWAM-$\alpha$ and 20.00\% for
OpenWAM-$\alpha$+UniHM, corresponding to improvements of 13.33
and 30.00 percentage points, respectively. The averages and margins
are computed from the unrounded condition-level rates.

The largest gain over the original OpenWAM-$\alpha$ occurs under
object variations. However, this condition also yields the lowest
success rate for all three methods, indicating that transfer to
unseen object instances remains challenging in this evaluation.
Overall, UA-WAM achieves higher success rates across all three
evaluated conditions without additional fine-tuning.
\subsection{Ablation study}

\begin{table}[t]
    \caption{Reconstruction with and without human-hand data. Both variants use UniDexTok.}
    \label{tab:unidextok_hand}
    \centering
    \small
    \setlength{\tabcolsep}{3pt}
    \begin{tabular*}{\columnwidth}{@{\extracolsep{\fill}}lrrrr@{}}
        \toprule
        & \multicolumn{2}{c}{MPJAE (deg) $\downarrow$} & \multicolumn{2}{c}{MPJPE (mm) $\downarrow$} \\
        \cmidrule(lr){2-3}\cmidrule(lr){4-5}
        Hand & With & Without & With & Without \\
        \midrule
        LinkerHand L6 & 0.15 & 0.27 & 0.15 & 0.27 \\
        LinkerHand L10 & 0.15 & 0.35 & 0.13 & 0.32 \\
        LinkerHand L20 & 1.08 & 1.75 & 0.91 & 1.57 \\
        Robotera XHand1 & 0.15 & 0.38 & 0.18 & 0.46 \\
        \midrule
        All & 0.16 & 0.37 & 0.18 & 0.43 \\
        \bottomrule
    \end{tabular*}
\end{table}

We evaluate two design choices in UDHM standardization.
The first ablation studies whether human-hand data should be included as an additional dexterous embodiment. As shown in Table~\ref{tab:unidextok_hand}, adding UDHM-processed human hand-object data improves model learning because it expands pose coverage while keeping all states in the same 22-dimensional semantic interface.
\textbf{This supports the view that the human hand should not only be treated as a retargeting source, but also as a valid training embodiment for state-token learning.}

\begin{table}[t]
    \caption{Reconstruction with and without semantic insertion. All metrics are lower-is-better.}
    \label{tab:semantic_insertion}
    \centering
    \small
    \setlength{\tabcolsep}{3pt}
    \begin{tabular*}{\columnwidth}{@{\extracolsep{\fill}}lrrr@{}}
        \toprule
        Method & MPJAE & MPJPE & FK error \\
        & (deg) & (mm) & (mm) \\
        \midrule
        UniDexTok & 0.24 & 0.25 & 0.53 \\
        \shortstack[l]{UniDexTok w/o\\semantic insertion} & 0.53 & 0.57 & 1.20 \\
        \bottomrule
    \end{tabular*}
\end{table}

The second ablation compares two mappings for robot-hand dimensions.
As shown in Table~\ref{tab:semantic_insertion}, in the append-and-pad variant, all available robot-hand coordinates are placed at the front of the vector and the remaining dimensions are padded with zero.
In the semantic-insertion variant used by UniDexTok, each available robot-hand coordinate is inserted into its corresponding UDHM dimension, and missing joints are padded with zero.
The semantic-insertion variant performs better, indicating that the model is not merely learning hand-specific numerical compression.
Instead, it benefits from the joint-level semantic alignment provided by the unified hand-state space.

\section{Conclusion}

We present UA-WAM, a world-action model framework for cross-embodiment
dexterous manipulation with a unified hand-state representation.
UDHM maps heterogeneous human-hand and robot-hand states into a
shared 22-DoF semantic interface, while UniDexTok learns structured
discrete representations from standardized real hand states using
an encoder, a factorized codebook, and a decoder shared across
embodiments. By integrating UniDexTok into the state-conditioning
pathway of OpenWAM-$\alpha$, UA-WAM provides a shared state encoding
for diverse dexterous hands and supports cross-embodiment policy
learning.

Our experimental evaluation covers state reconstruction and
downstream real-robot manipulation, including reconstruction
comparisons with UniHM and evaluations on eight tasks using the
Wuji Hand, LinkerHand L6, and LinkerHand O6. We particularly examine generalization ability to unseen objects and scenes.
These experiments demonstrate the effectiveness of UA-WAM in
cross-embodiment policy learning and suggest that unified hand
representations provide a practical foundation for generalizable
and data-efficient WAM-based dexterous manipulation.
The framework also offers a path toward robotic manipulation
systems that can accommodate rapidly evolving dexterous-hand
hardware.

%% file: content/llm_statement.tex
\section*{LLM Usage Statement}
OpenAI Codex was used to assist with translation and language editing; with literature searches and checks of technical descriptions and equations; and with migration to the CVPR 2027 LaTeX template, compilation, and formatting checks. The authors remain responsible for verifying all scientific claims, experimental results, and references, and for ensuring the completeness of this disclosure.

%% file: content/supplementary_body.tex
\section{Real-World Experimental Setup}
\label{sec:real_world_setup}

\begin{figure}
    \centering
    \includegraphics[width=\linewidth]{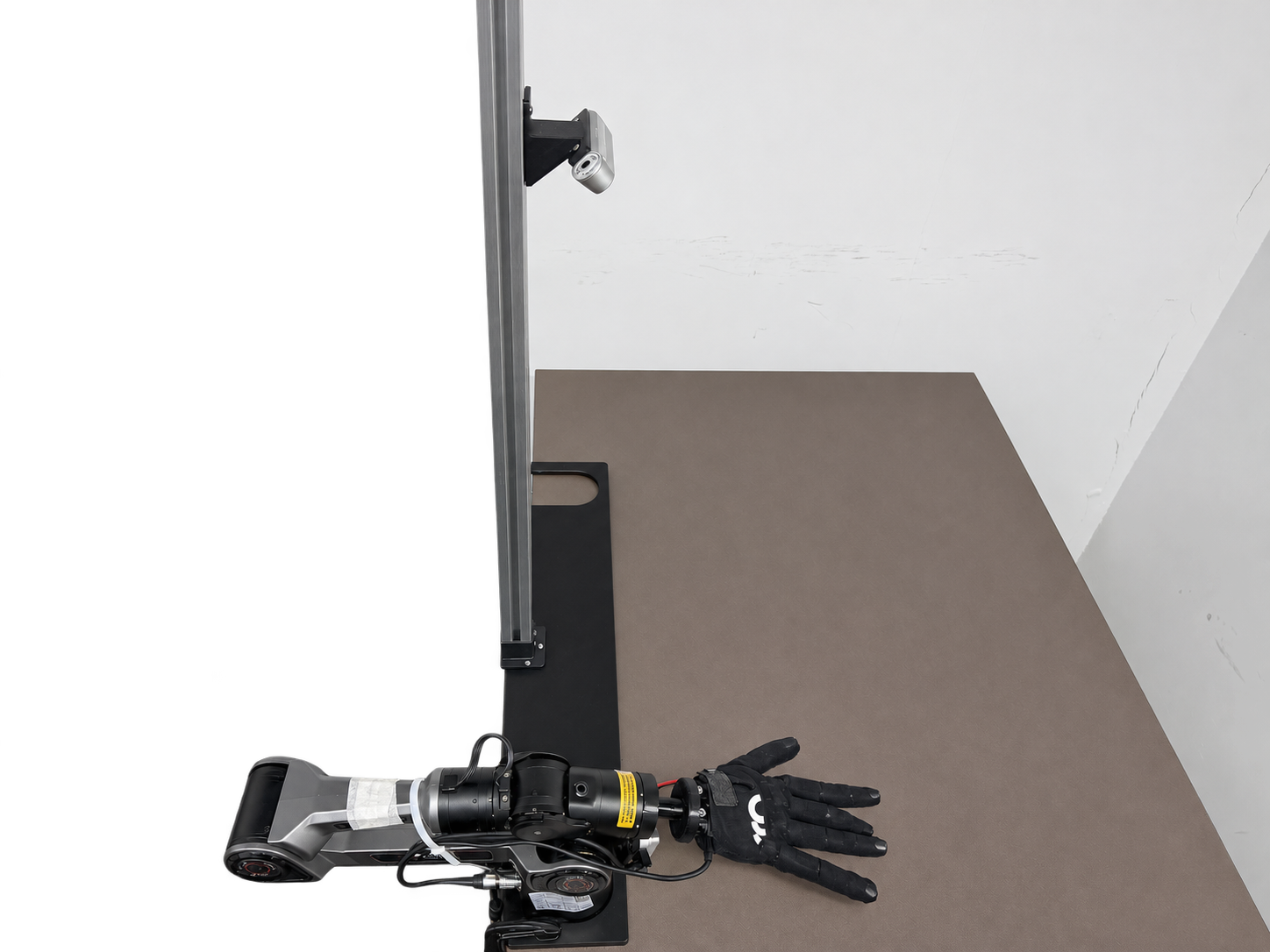}
    \caption{The tabletop setup
with a WUJI dexterous hand.}
    \label{fig:real_world_setup}
\end{figure}

\begin{figure}
    \centering
    \includegraphics[width=\linewidth]{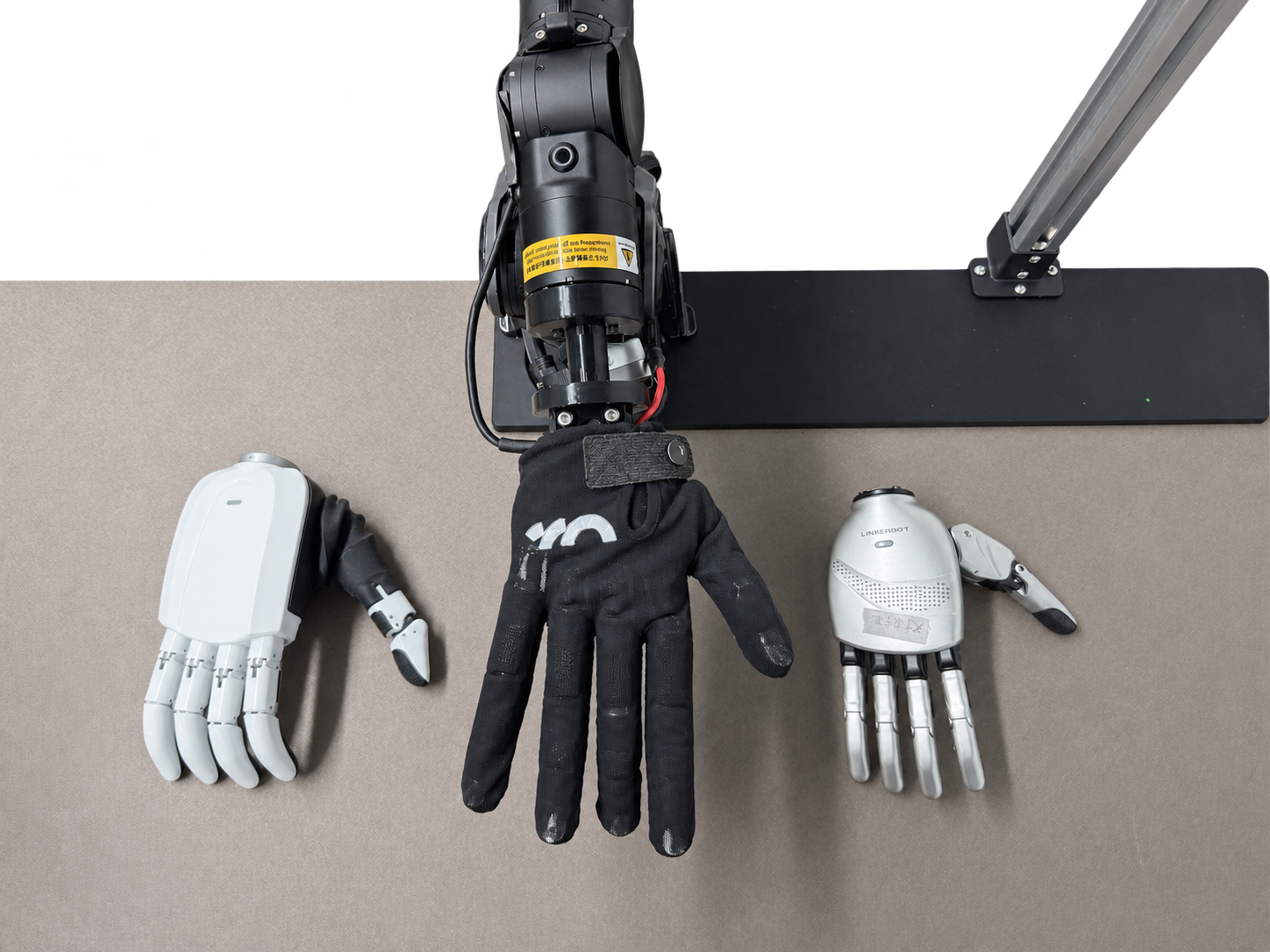}
    \caption{Dexterous hands used in our experiments.}
    \label{fig:dexterous_hands}
\end{figure}

\begin{figure*}
    \centering
    \includegraphics[width=\linewidth]{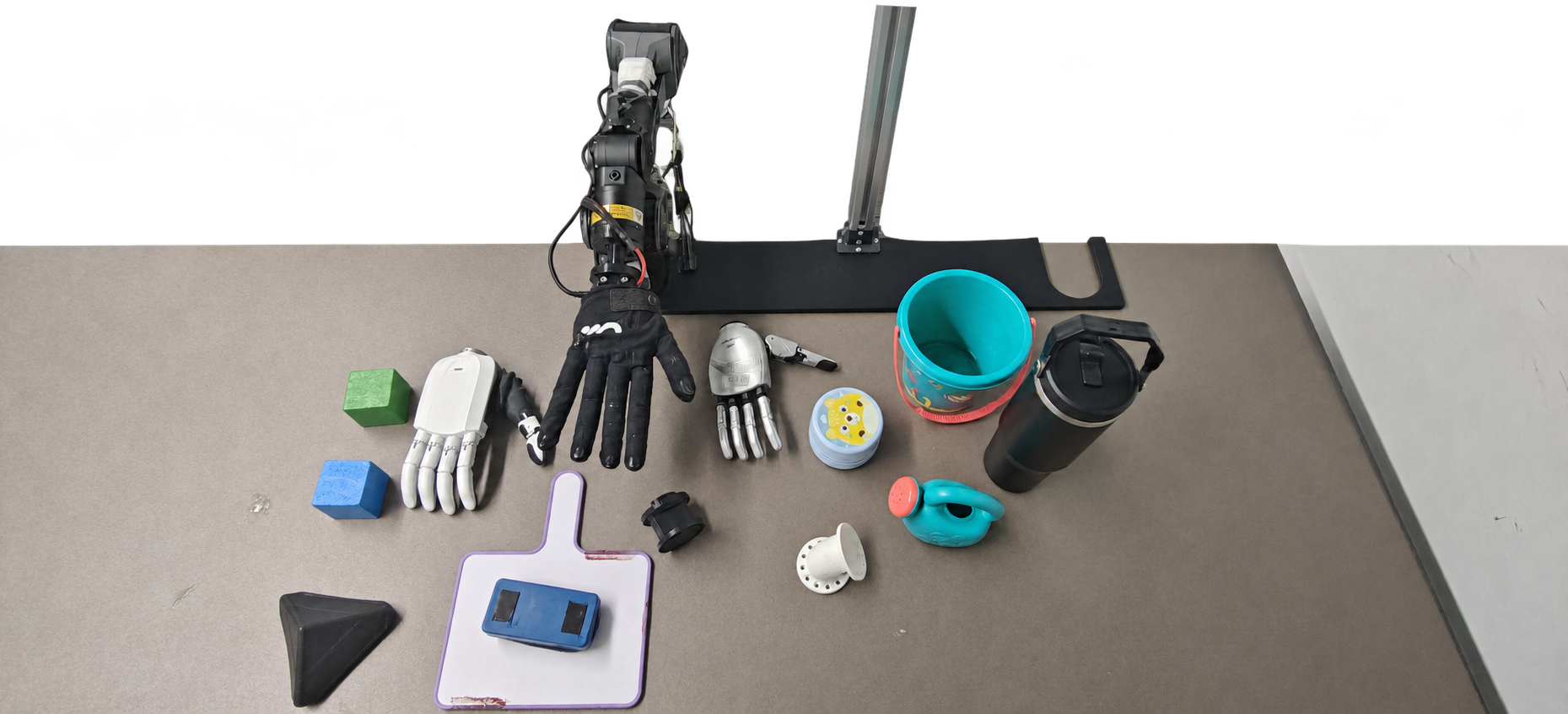}
    \caption{The complete set of objects and props used011
for real-world evaluation.}
    \label{fig:task_objects}
\end{figure*}

\paragraph{Tabletop setup.}
We conduct real-world tabletop experiments using a single
AgileX PiPER robotic arm equipped with different dexterous
hands across experiments. The arm is mounted at the edge
of the table, and each hand is attached to its end effector
through a corresponding 3D-printed flange adapter. This
configuration provides a common arm platform for evaluating
different dexterous hands.
Figure~\ref{fig:real_world_setup} shows the tabletop setup
with a WUJI dexterous hand.
Figure~\ref{fig:dexterous_hands} presents all dexterous hands
used in our experiments, and
Figure~\ref{fig:task_objects} shows the complete set of
objects and props used for real-world evaluation.

\paragraph{Camera setup.}

We use two Intel RealSense cameras to capture complementary
views of the manipulation scene. A RealSense D435 is mounted
on a fixed support beside the arm and provides top-view
RGB-D observations of the tabletop workspace. A RealSense
D405 is mounted beneath the robot wrist and provides
wrist-view RGB-D observations near the dexterous hand.
The fixed camera captures the overall scene layout and
the spatial arrangement of task objects, while the wrist
camera captures local details of the hand--object
interaction as the arm moves.

\section{Task definitions}
\begingroup
\raggedright   
\setlength{\parindent}{0pt} 

\textbf{(a) Place White Flange (PWF).}
Place the irregularly shaped white flange on the whiteboard.

\textbf{(b) Stack Blocks (SB).}
Place the blue wooden block on top of the green wooden block.

\textbf{(c) Stack Irregular Workpieces (SIW).}
Stack the irregularly shaped black workpieces so that they remain stable.

\textbf{(d) Open Drawer (OD).}
Grasp the drawer handle and pull the drawer open.

\textbf{(e) Open Cup Lid (OCL).}
Open the lid of the cup to expose its opening.

\textbf{(f) Erase the Blackboard (EB).}
Use a blackboard eraser to wipe the blackboard surface.

\textbf{(g) Vacuum Paper Scraps (VPS).}
Use a desktop vacuum cleaner to remove paper scraps from the tabletop.

\textbf{(h) Pour Water (PW).}
Grasp the kettle and tilt it to pour water into the bucket.
\par
\endgroup

\begin{figure*}
    \centering
    \includegraphics[width=1\linewidth]{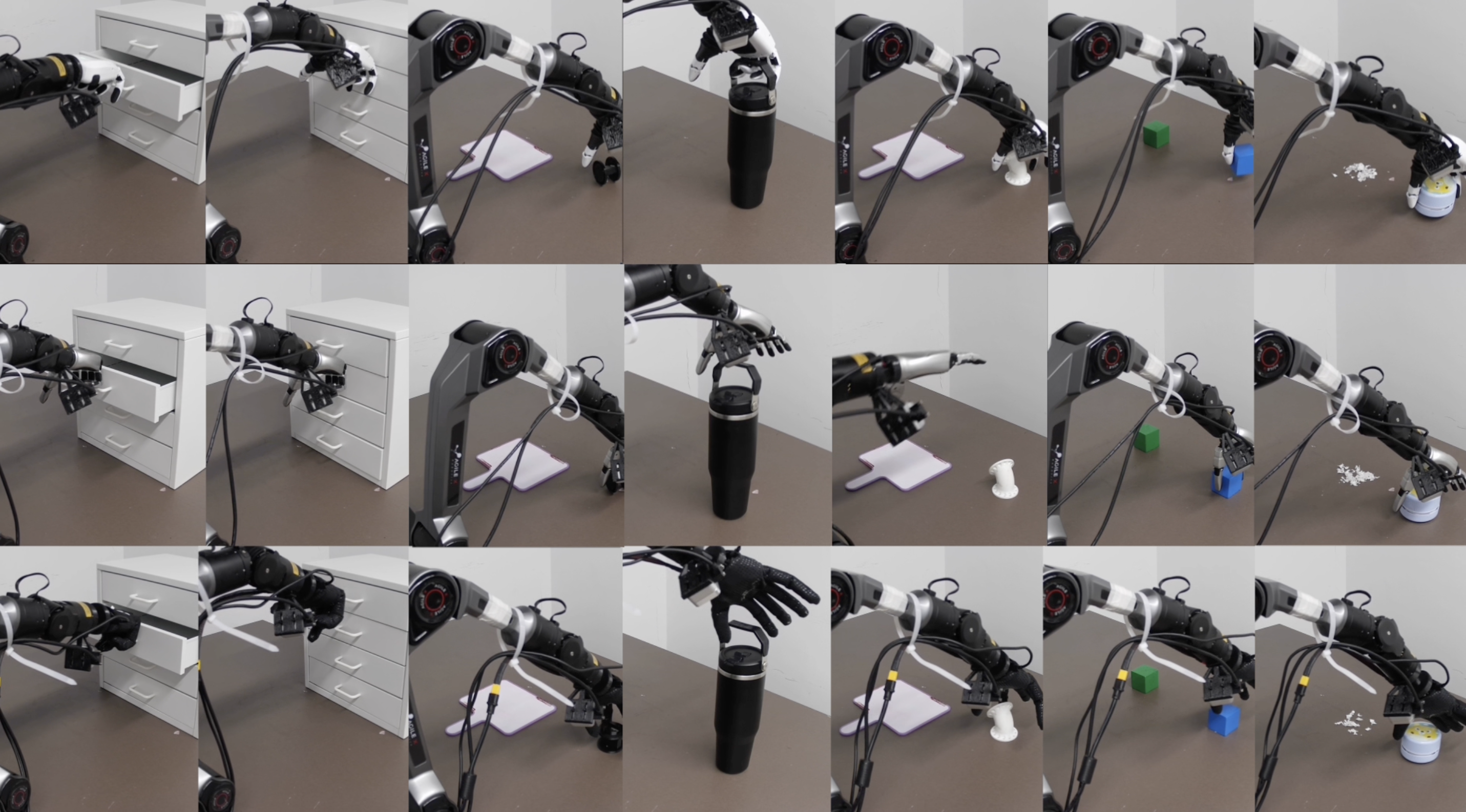}
    \caption{Tasks visualizations. We design 8 various tasks with 3 dexterous hands to test the model.}
    \label{fig:tasks}
\end{figure*}

\section{Offline generalization to unseen hand embodiments}
This section supplements the Inspire RH56E2 evaluation described in the main paper.

As shown in Table~\ref{tab:zero_few_shot}, in the zero-shot setting, UniDexTok achieves per-joint angle errors ranging from $4.14^\circ$ to $7.85^\circ$, with the largest error occurring in index finger metacarpophalangeal (MCP) joint pitch. Fingertip FK errors range from 7.73 to 16.05~mm. After few-shot adaptation, the errors of all six active joints decrease substantially. Thumb carpometacarpal (CMC) joint pitch and yaw errors decrease to $1.85^\circ$ and $1.69^\circ$, corresponding to reductions of 62.4\% and 69.0\%, respectively. The MCP pitch errors of the four non-thumb fingers are all below $2.08^\circ$, with index finger MCP pitch showing the largest relative reduction of 78.6\%. Fingertip FK errors also decrease by 58.5--78.8\%, with the index fingertip error decreasing from 16.05 to 3.40~mm. These results indicate that UniDexTok can transfer to an unseen hand embodiment and adapt with a small fraction of target-domain data, substantially reducing the domain gap between hand embodiments.

These results suggest that the unified tokenizer, consisting of a shared encoder, codebook, and decoder, is a key factor enabling both zero-shot transfer and few-shot adaptation. By learning a common discrete state space across hand embodiments, UniDexTok allows an unseen hand to be mapped into the same token representation and subsequently adapted using only a small amount of target-domain data.

\begin{table*}[t]
\caption{Zero-shot and few-shot reconstruction errors with Inspire hand. Joint-angle errors are reported in degrees, and fingertip-position errors are reported as FK error.}
\label{tab:zero_few_shot}
\centering
\footnotesize
\setlength{\tabcolsep}{4pt}
\renewcommand{\arraystretch}{0.95}

\resizebox{\textwidth}{!}{
\begin{tabular}{lccc@{\hspace{14pt}}lccc}
    \toprule
    \multicolumn{4}{c}{MPJAE (deg) $\downarrow$} & \multicolumn{4}{c}{FK Error (mm) $\downarrow$} \\
    \cmidrule(lr){1-4}\cmidrule(lr){5-8}
    \textbf{Joint} & \textbf{Zero-shot} & \textbf{Few-shot} & \textbf{Error Reduction}
    & \textbf{Finger} & \textbf{Zero-shot} & \textbf{Few-shot} & \textbf{Error Reduction} \\
    \midrule
    Thumb CMC pitch  & 4.91 & 1.85 & 62.4\% & Thumb  & 11.88 & 4.93 & 58.5\% \\
    Thumb CMC yaw    & 5.44 & 1.69 & 69.0\% & Index  & 16.05 & 3.40 & 78.8\% \\
    Index MCP pitch  & 7.85 & 1.68 & 78.6\% & Middle & 13.43 & 3.73 & 72.2\% \\
    Middle MCP pitch & 6.29 & 1.76 & 72.1\% & Ring   & 11.30 & 4.15 & 63.3\% \\
    Ring MCP pitch   & 5.58 & 2.08 & 62.8\% & Pinky  & 7.73  & 2.65 & 65.7\% \\
    Pinky MCP pitch  & 4.14 & 1.42 & 65.7\% &        &       &      &        \\
    \bottomrule
\end{tabular}}

\end{table*}

\section{Qualitative reconstruction comparison}
\begin{figure*}[t]
    \centering
    \setlength{\parskip}{0pt}

    \begin{overpic}[width=1.0\linewidth]{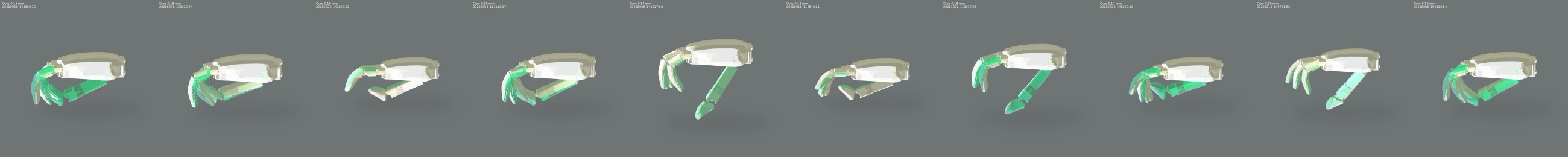}
        \put(1,7.5){\small\textbf{(a)}}
    \end{overpic}\\
    \includegraphics[width=1.0\linewidth]{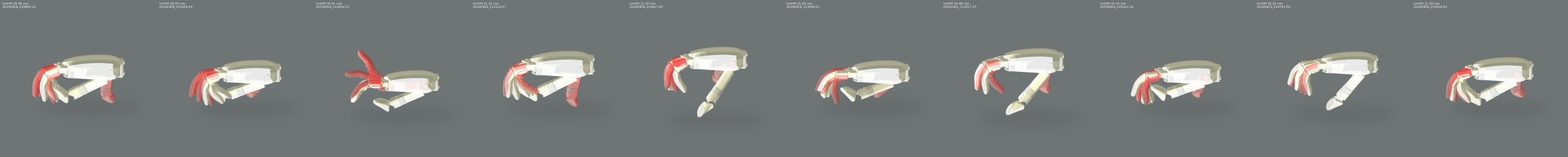}\\
    \begin{overpic}[width=1.0\linewidth]{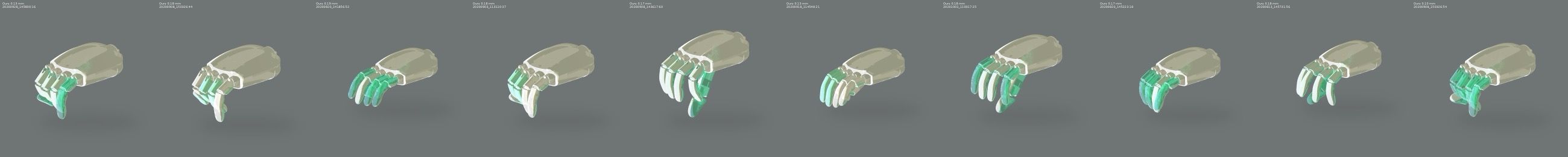}
        \put(1,7.5){\small\textbf{(b)}}
    \end{overpic}\\
    \includegraphics[width=1.0\linewidth]{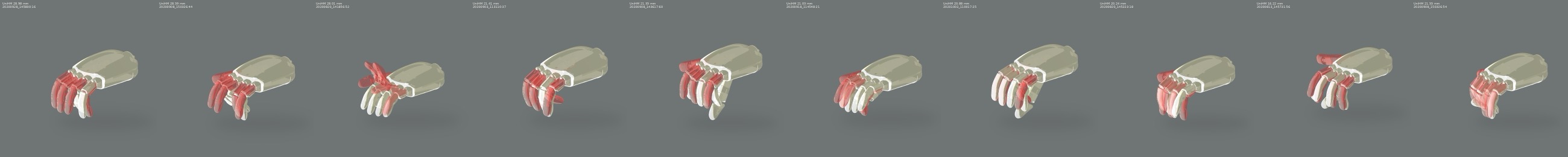}

    \caption{
    Visual comparison of reconstruction results across different views. (a) Side view of UniDexTok and UniHM reconstruction. 
    (b) Oblique view of UniDexTok and UniHM reconstruction. White hands denote ground-truth states, green hands denote UniDexTok reconstructions, and red hands denote UniHM reconstructions.
    }
    \label{fig:visualize_reconstruction}
\end{figure*}
To provide a qualitative comparison between UniDexTok and UniHM, we randomly select 10 hand states from different hand embodiments and visualize their reconstruction results in the SAPIEN simulator, as shown in Figure~\ref{fig:visualize_reconstruction}. The white hand denotes the ground-truth state before reconstruction, the green hand denotes the UniDexTok reconstruction, and the red hand denotes the UniHM reconstruction. These visual comparisons show that UniDexTok reconstructs the target hand states more accurately than UniHM.

\section{Representation quality}

To evaluate the semantic discriminability of the learned representations, we construct a 13-class gesture classification benchmark. We use a bare-hand teleoperation system to control a LinkerHand L6 right hand: the operator performs target gestures in front of a camera, the system detects 21 hand keypoints via MediaPipe in real time, maps the keypoint angles to 6 joint control values of the L6 through a piecewise-linear retargeting algorithm to drive the robot hand, and simultaneously records the robot hand's joint states. We sequentially collect 13 gestures with 10 frames per gesture, yielding 130 samples in total. The 13 gesture classes span two groups: (i)~Chinese numeric hand gestures 1--10, realized as sequential finger extensions---index only (1), index+middle (2), index+middle+ring (3), all four fingers (4), five-finger spread (5), thumb+pinky (6), thumb+index (7), thumb+index+middle (8), half-curled index (9), and fist (10); (ii)~directional single-digit gestures---thumbs-up, middle finger, and pinky. All samples are standardized to 22-dimensional joint angles via UDHM and normalized by $\pi$ before being fed into the model. We extract encoder output features (embedding) and vector-quantized features (quantized) with frozen encoder parameters, then evaluate via linear probing and $k$-nearest neighbor retrieval. Linear probing trains a single-layer linear classifier, while $k$-NN retrieval uses cosine distance for nearest neighbor search and majority voting.

\par\noindent
\begin{minipage}{\linewidth}
    \captionof{table}{Representation quality. Emb.: embedding;
    Quant.: quantized features. kNN uses embeddings.
    Values are percentages.}
    \label{tab:representation_quality}

    \centering
    \small
    \setlength{\tabcolsep}{4pt}

    \begin{tabular*}{\linewidth}{@{\extracolsep{\fill}}lrrrr@{}}
        \toprule
        Model
        & \multicolumn{2}{c}{Linear probing $\uparrow$}
        & \multicolumn{2}{c}{kNN recall $\uparrow$} \\
        \cmidrule(lr){2-3}\cmidrule(lr){4-5}
        & Emb. & Quant. & Top-1 & Top-3 \\
        \midrule
        UniHM & 96.15 & 84.62 & 96.15 & 96.15 \\
        Ours & \textbf{100} & \textbf{100}
             & \textbf{100} & \textbf{100} \\
        \bottomrule
    \end{tabular*}
\end{minipage}
\par\medskip

Table~\ref{tab:representation_quality} compares the representational quality of UniDexTok and UniHM on a 13-class gesture classification benchmark using 130 hand-crafted gesture samples. With continuous embedding features, UniDexTok achieves 100\% linear probing accuracy, outperforming UniHM (96.15\%). The k-NN retrieval results further confirm this advantage: UniDexTok reaches 100\% top-1 and top-3 accuracy, while UniHM attains 96.15\% at both $k$=1 and $k$=3. The key difference emerges after vector quantization. With quantized features, UniDexTok's linear probing accuracy remains stable at 100\%---zero degradation from its continuous counterpart---whereas UniHM drops sharply from 96.15\% to 84.62\%. Analysis of the misclassified samples reveals that UniHM's single-codebook assigns identical discrete codes to visually distinct gestures, producing irreversible confusion that the factorized codebook avoids entirely. This result highlights a fundamental limitation of single-codebook VQ for cross-embodiment hand-state tokenization: while it can approach multi-codebook performance in the continuous embedding space, its discrete representations suffer from information collapse that make them unsuitable for retrieval and generation tasks requiring discrete tokens.